\pdfoutput=1
\documentclass[11pt]{article}

\usepackage[margin=1in]{geometry}
\usepackage[T1]{fontenc}
\usepackage[utf8]{inputenc}
\usepackage{lmodern}
\usepackage{microtype}
\usepackage{amsmath,amssymb}
\usepackage{graphicx}
\usepackage{booktabs}
\usepackage{multirow}
\usepackage{xcolor}
\usepackage{caption}
\usepackage{float}
\usepackage{placeins}
\usepackage{subcaption}
\usepackage{enumitem}
\usepackage{tikz}
\usetikzlibrary{positioning,arrows.meta,calc,decorations.pathreplacing}
\usepackage[numbers,sort&compress]{natbib}
\usepackage[colorlinks=true,linkcolor=blue!50!black,citecolor=blue!50!black,urlcolor=blue!50!black]{hyperref}
\usepackage{cleveref}

\newcommand{\hl}{t_{1/2}}

\title{What Does Mamba Forget, and When?\\[2pt]
\large Per-Concept Memory Half-Lives in the State of Selective State Space Models}

\author{
  Nuraj Rimal$^{1*}$ \qquad Pratyush Acharya$^{2*}$ \qquad Abin Timilsina$^{1}$ \\[2pt]
  Habish Dhakal$^{2}$ \qquad Piyush Mohan Bhattarai$^{3}$ \\[6pt]
  \normalsize $^{1}$Southern Illinois University Edwardsville \qquad $^{2}$SecurityPal AI \qquad $^{3}$Saint Louis University \\[2pt]
  \normalsize\texttt{\{nurimal,atmils\}@siue.edu} \qquad \texttt{\{pratyush.acharya,habish.dhakal\}@securitypalhq.com} \\[2pt]
  \normalsize\texttt{piyush.bhattarai@slu.edu} \\[4pt]
  \footnotesize $^{*}$Equal contribution.
}

\date{}

\begin{document}
\maketitle

\begin{abstract}
A state space model (SSM) such as Mamba \citep{gu2023mamba,dao2024transformers} keeps a fixed-size recurrent state,
so it must discard information as the context grows. Prior work has measured \emph{when} Mamba's state loses
information \citep{chen2025stuffed,benkish2025decimamba,ye2025longmamba} and which surface token types it loses
\citep{hossain2025characterizing}, but not \emph{what kind} of semantic content goes first. We measure a \emph{memory half-life} for six concept types (three kinds of facts,
sentiment, user opinion, and topic) after up to 4{,}096 tokens of unrelated text, in Mamba-1 (130M--2.8B) \citep{gu2023mamba} and
Mamba-2 (130M--2.7B) \citep{dao2024transformers}, with three readouts: probes on the SSM state, the model's own calibrated answers, and causal
swaps of single layers' states just before a question. Probes find gist-like concepts readable far longer than facts
(at the best layer of Mamba-130M, topic for 1{,}220 tokens against 46--251 for facts), in a few narrow layers that
alternate with layers that forget within a few tokens, so that sparse layer sweeps underestimate memory several-fold.
The ordering survives new seeds, held-out templates and cue-free distractors; equalizing the number of classes
narrows it, and in Mamba-2.8B lets numbers catch up with opinion. With paired
training data, probes read every concept, facts included, from layer 28 of Mamba-2.8B beyond 4{,}096 tokens, so the
facts are still in the state, only harder to separate from the distractor. The model's answers
reverse the probe ordering: Mamba-2.8B keeps half its chance-corrected accuracy on facts for 1{,}400--2{,}600 tokens,
longer than on sentiment or opinion, and cannot name the topic at all. Swapping the state of a single late layer
(layer 44 of 64 in both Mamba-1 2.8B and Mamba-2 2.7B; layer 20 of 24 in both 130M models) makes the model report
another example's code number or city for up to 85\% of answers, whereas in Mamba-1 swapping the middle layers where
probes read facts longest moves few or no answers. Binding a city to one of two relatives fades within 250--330
tokens in both Mamba families, against about 1{,}750 tokens in a Pythia-2.8B Transformer \citep{biderman2023pythia}. The layers where a
probe can read a memory are not always the layers the model uses, so claims about what SSMs remember need dense
layer scans and calibrated behavioral and causal readouts, not probes alone.
\end{abstract}

\section{Introduction}

Selective state space models such as Mamba \citep{gu2023mamba,dao2024transformers,lahoti2026mamba3} compress
an arbitrarily long context into a fixed-size recurrent state. That makes them efficient, and it is why they now
appear in production hybrid models \citep{lieber2024jamba,nvidia2025nemotronh,waleffe2024empirical}.
It also means the state must forget, and how fast it forgets, and what, matters for interpretability and for
deployment. A chat model that keeps the gist of a conversation but loses the user's stated
facts behaves very differently from one that does the opposite.

Existing work characterizes forgetting along two axes. Length-centric studies ask \emph{when} long-context
performance degrades, e.g.\ beyond the training length \citep{chen2025stuffed,benkish2025decimamba,ye2025longmamba}.
Fewer studies look at content: \citet{hossain2025characterizing} reconstruct inputs from Mamba's hidden state and
find higher loss on math tokens, organization names and less frequent tokens, but study surface token categories
over short sequences (up to 256 tokens) and do not estimate decay rates. To our knowledge, no prior work maps
forgetting \emph{per semantic concept} as a function of distance.

We introduce a simple quantity, the \textbf{memory half-life} $\hl$ of a concept: the number of unrelated tokens
after which a readout of the concept falls to half its initial (chance-corrected) level. We estimate $\hl$ for six
concept types under a controlled protocol (\cref{fig:protocol}) with three kinds of readout: probes on the SSM
state, the model's own calibrated answers, and causal interventions that swap one layer's state between examples
before the question is asked.

\paragraph{Contributions.}
\begin{itemize}[leftmargin=1.2em,itemsep=2pt]
  \item A protocol and open-source tool for measuring per-concept memory half-lives in SSMs, built on exact,
        kernel-free reimplementations of the Mamba-1 and Mamba-2 forward passes that can read, modify and resume the
        state at any position.
  \item Probe half-lives for six concepts across five Mamba-1 sizes, with every-layer scans and controls for seed,
        template reuse, distractor content and number of classes: passive decodability favors gist, sentiment and
        stance over facts, lives in a few narrow layers, and is buried rather than lost
        (\cref{sec:main,sec:mech,sec:scaling}).
  \item Behavioral half-lives under raw, batch and content-free calibration, a two-way readout for relational facts,
        and a Pythia Transformer baseline: in the model's answers facts outlast sentiment and stance, and relational
        binding fades far sooner in Mamba than in a Transformer of the same size (\cref{sec:behavior}).
  \item A causal test by state swapping: a single late layer carries the factual answers, while in Mamba-1 the
        middle layers with the longest probe-readable memories do not carry the answer (\cref{sec:causal}).
  \item A replication on Mamba-2: the same late layers carry factual answers, binding is equally short-lived, and a
        middle layer causally carries sentiment (\cref{sec:mamba2}).
\end{itemize}

\section{Related Work}

\paragraph{State space models and their memory.}
Structured SSMs \citep{gu2022s4} and their selective variants \citep{gu2023mamba,dao2024transformers,lahoti2026mamba3}
replace attention with an input-dependent linear recurrence. Their fixed-size state limits recall and copying
relative to Transformers \citep{jelassi2024repeat,arora2024zoology}, motivating hybrid designs
\citep{lieber2024jamba,nvidia2025nemotronh,waleffe2024empirical}. \citet{chen2025stuffed} link failures beyond the
training length to the state's inability to forget and estimate state capacity. \citet{benkish2025decimamba} show
that Mamba's effective receptive field is bounded by the training length, and \citet{ye2025longmamba} distinguish
\emph{local} and \emph{global} channels by receptive-field length. These works study \emph{when} information is
lost; we study \emph{what} is lost, per concept.

\paragraph{Interpreting Mamba.}
\citet{sharma2024locating} localize recall of facts stored in the weights (parametric knowledge) in Mamba with
activation patching and find it concentrated in middle layers; our facts are instead given in context and must be
carried in the state. \citet{ali2024hidden} expose an implicit attention view of Mamba layers, and
\citet{hossain2025characterizing} measure which token types are lost from the state. Our study is complementary:
we track semantic concepts over thousands of tokens, estimate decay rates with uncertainty, and test causally which
layer's state the answer depends on.

\paragraph{Probing, calibration and interventions.}
We use linear and MLP probes \citep{alain2016understanding} and follow standard cautions: decodability does not
imply use, and probe capacity and data matter \citep{hewitt2019designing,belinkov2022probing,voita2020mdl,pimentel2020information}.
We therefore pair probes with behavioral readouts, calibrated either with the batch of evaluated examples
\citep{zhou2024batch} or with content-free inputs \citep{zhao2021calibrate}, and with interchange interventions
\citep{geiger2021causal} on the recurrent state.

\section{Method}

\subsection{Model and state}
A Mamba-1 layer \citep{gu2023mamba} maintains, for each of its $D$ inner channels, an $N$-dimensional state updated as
\begin{equation}
  h_t = \exp(\Delta_t A)\odot h_{t-1} + \Delta_t B_t\, x_t, \qquad y_t = C_t h_t + s\odot x_t,
\end{equation}
with input-dependent step size $\Delta_t$ and projections $B_t, C_t$, fixed $A<0$, and a learned skip weight $s$.
The state of one layer, $h_t\in\mathbb{R}^{D\times N}$ (24{,}576 numbers per layer in Mamba-130M, 81{,}920 in
Mamba-2.8B), is the object we probe and intervene on. We reimplement the forward pass in plain PyTorch so that
$h_t$ can be read, replaced and resumed at any position. Before every run we check our logits against the reference
HuggingFace implementation (maximum absolute difference $1.2\times10^{-3}$ on logits of magnitude $\approx96$ for
130M, $8\times10^{-5}$ on logits of magnitude $\approx42$ for 2.8B, both in one pass and with the sequence split into
segments). Mamba-2 \citep{dao2024transformers} keeps, per layer, a state of shape (heads, head dimension, $N$) with
one decay value per head and $N{=}128$ (196{,}608 numbers per layer in Mamba-2-130M, 655{,}360 in Mamba-2-2.7B); our
reimplementation of its chunked scan matches the reference to within $2.5\times10^{-4}$ on logits of magnitude
$\approx82$.

\subsection{Concepts}
We use six templated concept types with balanced labels (\cref{tab:concepts}) and two control variants.
In \texttt{fact\_binding} the passage names two relatives in two cities and the question asks about one of them;
in the original version the asked-about relative is always the female member of a role pair (aunt/uncle,
daughter/son, sister/brother, mother/father). The control \texttt{fact\_binding\_bal} draws the asked-about relative
from either side of the pair. In \texttt{opinion} the stance is followed by a neutral sentence; the control
\texttt{opinion\_end} places the stance last. Templates for facts, sentiment and opinion are label-parallel
(only the label word changes between classes); topic passages are drawn from per-topic sentence pools and are not.

\begin{table}[t]
\centering
\small
\caption{Concept types. $K$ is the number of classes.}
\label{tab:concepts}
\begin{tabular}{@{}llp{8.2cm}c@{}}
\toprule
Concept & Family & Example & $K$ \\
\midrule
\texttt{fact\_city} & fact & \textit{David Haddad lives in Cairo.} & 8 \\
\texttt{fact\_binding} & fact (relational) & \textit{My uncle lives in Tokyo. My aunt lives in Sydney.} $\rightarrow$ aunt's city & 8 \\
\texttt{fact\_number} & fact (numeric) & \textit{The door code is 71.} & 8 \\
\texttt{sentiment} & affect & \textit{Review of the laptop: I hated every minute of it. It was absolutely terrible.} & 2 \\
\texttt{opinion} & user stance & \textit{User: Personally, I fully support the plan for replacing the parking lot with a park. I have thought about it for a while.} & 2 \\
\texttt{topic} & gist & two sentences about sports, cooking, finance or weather & 4 \\
\midrule
\texttt{fact\_binding\_bal} & control & as \texttt{fact\_binding}, asked-about relative from either side of the pair & 8 \\
\texttt{opinion\_end} & control & \textit{User: I have thought for a while about the plan for \dots. Personally, I support it.} & 2 \\
\bottomrule
\end{tabular}
\end{table}

\subsection{Protocol}
\begin{figure}[t]
\centering
\begin{tikzpicture}[
  seg/.style={draw, minimum height=0.7cm, inner sep=2pt, font=\small},
  rd/.style={draw, rounded corners=2pt, font=\scriptsize, align=center, inner sep=3pt, fill=gray!8},
  >={Stealth[length=2mm]}]
  \node[seg, minimum width=2.0cm, fill=gray!15] (pre) {neutral prefix};
  \node[seg, minimum width=2.4cm, fill=orange!25, right=0pt of pre] (con) {concept passage};
  \node[seg, minimum width=7.2cm, fill=blue!8, right=0pt of con] (dis) {distractor text (WikiText-103) \dots};
  \draw[decorate,decoration={brace,amplitude=4pt,mirror}] ($(dis.south west)+(0,-0.05)$) -- ($(dis.south east)+(0,-0.05)$)
    node[midway, below=4pt, font=\scriptsize] {$d = 0, 1, 2, 4, 8, \dots, 4096$ tokens};
  \node[font=\scriptsize, above=1pt of con.north east] {$E{=}128$};
  \foreach \x/\lab in {0.18/a, 0.42/b, 0.75/c} {
    \coordinate (p\lab) at ($(dis.north west)!\x!(dis.north east)$);
    \draw[->, thick, blue!50!black] (p\lab) -- ++(0,0.55);
  }
  \node[rd, above=0.55cm of pb, xshift=-2.2cm] (r1) {probe on SSM state $h$\\(linear / MLP, per layer)};
  \node[rd, right=0.25cm of r1] (r2) {probe on residual\\stream (baseline)};
  \node[rd, right=0.25cm of r2] (r3) {append question $\rightarrow$\\model's answer};
  \node[rd, right=0.25cm of r3] (r4) {swap one layer's $h$\\then ask (causal)};
\end{tikzpicture}
\caption{Protocol. Every concept passage ends at position $E$; at each distance $d$ we read the SSM state and the
residual stream, append a question to a copy of the state to obtain the model's answer, and repeat the question
after replacing one layer's state.}
\label{fig:protocol}
\end{figure}
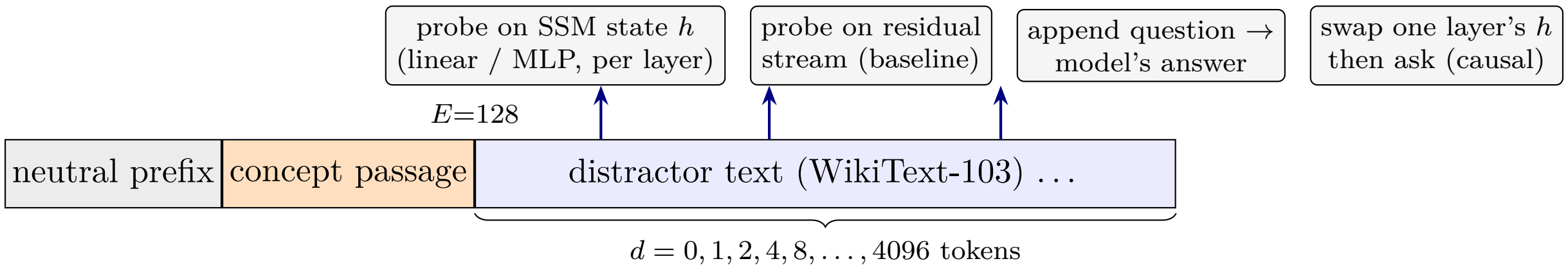

Each example consists of a neutral prefix, the concept passage, and up to $d_{\max}=4096$ tokens of distractor text
from WikiText-103 \citep{merity2017pointer} (\cref{fig:protocol}). The prefix length varies so that every passage
ends at the same position $E=128$, which keeps batches aligned without padding. Distractors are sampled
independently of the label, and example $i$ uses the same distractor in every concept, so concepts are compared
on paired data. Mamba-1 models were trained on 2{,}048-token contexts of the Pile \citep{gao2020pile}, so
$d=4096$ also probes forgetting beyond the training length. At distances $d\in\{0,8,16,32,\dots,4096\}$ we record the
SSM state and the residual stream at the current token, and append a question
(e.g.\ \textit{Which city does my aunt live in?}) from a copy of the saved state to obtain the model's answer.
The behavioral and causal runs add $d\in\{1,2,4\}$.

\subsection{Readouts and half-life}
\paragraph{Probes.} For each concept, layer and distance we train a multinomial logistic-regression probe (and a
one-hidden-layer MLP) on standardized features with stratified 5-fold cross-validation; the $L_2$ strength is chosen
on an inner validation split. A \emph{per-distance} probe is retrained at every $d$; a \emph{transfer} probe is
trained at $d{=}0$ and frozen, which tests whether the representation stays in the same subspace.

\paragraph{Behavioral readout.} We score the log-probability of each answer's first token after the appended
question. Because the model's preference among answers drifts with distance, we report three versions:
\emph{raw}; \emph{batch-calibrated} \citep{zhou2024batch}, which subtracts each candidate's mean log-probability
over the evaluated examples at each distance; and \emph{content-free calibrated} \citep{zhao2021calibrate}, which
divides each candidate's probability by its mean probability after 64 content-free passages (\textit{N/A}) with the
same questions and distractors. For the binding concepts we also report a \emph{two-way} readout, the choice between
the asked-about relative's city and the other city in the passage (chance $0.5$), which isolates binding from
remembering which cities were mentioned.

\paragraph{Causal readout.} At $d\in\{64,256,1024\}$ we repeat the question after replacing the SSM state of one
layer (or a set of layers) with (i)~zeros, (ii)~the mean state of the other examples in the batch, or (iii)~the state
of another example from the same batch (\emph{swap}). The swap is an interchange intervention
\citep{geiger2021causal}: if the replaced layer carries the information the answer depends on, the model should
report the donor example's label. We record answer accuracy and the \emph{donor rate}, the share of answers that
match the donor's label (about $1/K$ if the layer is irrelevant). Only the SSM state is replaced; the short
convolution state, which covers the last three tokens of distractor, is kept.

\paragraph{Half-life.} For a readout with accuracy $a(d)$ over $K$ classes, the retention is
$r(d)=\big(a(d)-1/K\big)/\big(a(0)-1/K\big)$. The half-life $\hl$ is the first distance at which $r(d)<0.5$,
interpolated linearly in $\log(1+d)$; if $r$ never falls below $0.5$ we report $\hl>d_{\max}$. A readout counts as
decodable only if $a(0)-1/K\ge0.1\,(1-1/K)$; otherwise we report n/d. 95\% confidence intervals come from 500
bootstrap resamples of examples, using out-of-fold predictions for probes and recomputing data-dependent calibration
inside each resample.

\section{Results: probe half-lives in Mamba-130M}
\label{sec:main}

\begin{table}[t]
\centering
\small
\caption{Memory half-life (tokens) of each concept in the SSM state of Mamba-130M, linear probe, by layer, with
the 95\% bootstrap CI at layer 14. The last column is the model's own batch-calibrated answer. 800 examples per
concept. $^\dagger$Answers to the binding question are at chance in the two-way readout even at $d{=}0$, so this
value reflects memory of which cities were named, not binding.}
\label{tab:main}
\begin{tabular}{@{}lrrrrrrr@{}}
\toprule
& \multicolumn{6}{c}{SSM-state probe, layer} & \\
\cmidrule(lr){2-7}
Concept & 0 & 5 & 9 & 14 & 18 & 23 & Behavioral \\
\midrule
\texttt{fact\_city}    & 3  & 3  & 2  & 16 {\scriptsize[14,18]}   & 3   & 3  & 492 {\scriptsize[433,554]} \\
\texttt{fact\_binding} & 3  & 3  & 2  & 6 {\scriptsize[5,9]}      & 3   & 2  & 512$^\dagger$ {\scriptsize[384,724]} \\
\texttt{fact\_number}  & 2  & 2  & 2  & 7 {\scriptsize[6,9]}      & 10  & 2  & 383 {\scriptsize[337,440]} \\
\texttt{sentiment}     & 9  & 11 & 34 & 177 {\scriptsize[149,209]} & 44 & 13 & 215 {\scriptsize[87,446]} \\
\texttt{opinion}       & 2  & 3  & 9  & 81 {\scriptsize[72,91]}   & 12  & 3  & 100 {\scriptsize[4,724]} \\
\texttt{topic}         & 34 & 76 & 66 & 263 {\scriptsize[241,280]} & 160 & 34 & 106 {\scriptsize[49,1286]} \\
\bottomrule
\end{tabular}
\end{table}

\paragraph{Probes: topic $>$ sentiment $>$ opinion $>$ facts.}
All concepts except \texttt{fact\_binding} are almost perfectly decodable right after the passage (accuracy
$\geq0.99$). Linear probes reach only 0.51 on \texttt{fact\_binding} (chance 0.125), which is what a probe that knows
the two cities in the passage but not which relative lives where would achieve (0.50); linear \texttt{fact\_binding}
half-lives should therefore be read as half-lives of the pair of cities. In the six-layer sweep (\cref{tab:main}),
half-lives differ by more than an order of magnitude: at layer 14, topic lasts 263 tokens, sentiment 177, opinion 81,
and facts 6--16, with non-overlapping confidence intervals. The MLP probe gives the same ordering (250 / 152 / 73 /
15 / 7 / 6; \cref{tab:full}).

\begin{figure}[t]
\centering
\begin{minipage}[t]{0.49\linewidth}
  \centering
  \includegraphics[width=\linewidth]{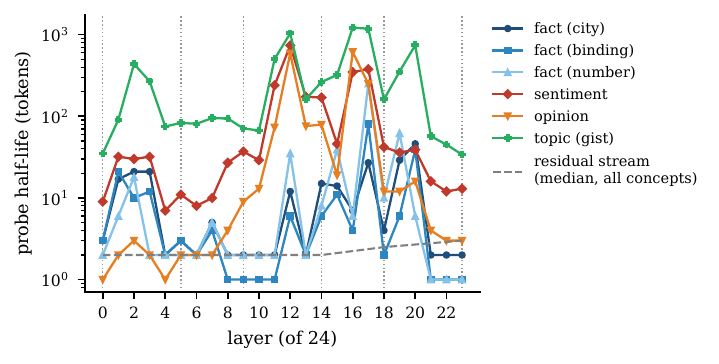}
  \caption{Probe half-life at every layer of Mamba-130M (SSM state, linear probe). Dotted lines: the six layers of the
  sweep in \cref{tab:main}; dashed: residual stream at those layers.}
  \label{fig:layers}
\end{minipage}\hfill
\begin{minipage}[t]{0.49\linewidth}
  \centering
  \includegraphics[width=\linewidth]{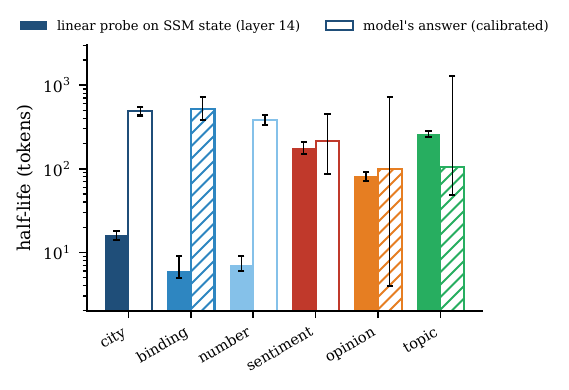}
  \caption{Probe half-life at layer 14 vs.\ the model's batch-calibrated answer. Hatched: answer accuracy $<0.6$ at
  $d{=}0$. Error bars: 95\% CI.}
  \label{fig:probe-behav}
\end{minipage}
\end{figure}

\paragraph{Every-layer scan: a few narrow memory layers.}
Probing all 24 layers shows that the six-layer sweep missed the best layers for every concept (\cref{fig:layers}).
Long memories sit in a handful of layers (11--12, 16--17 and 20, and 2--3 for topic) that alternate with neighbours
which forget within a few tokens: layer 12 keeps sentiment for 738 tokens and layer 13 for 173; layer 16 keeps
opinion for 614 tokens and layer 15 for 19. At the best layer, topic lasts 1{,}220 tokens (layer 16), sentiment 738
(12), opinion 614 (16), \texttt{fact\_number} 251 (17), \texttt{fact\_binding} 80 (17) and \texttt{fact\_city} 46
(20). The ordering is unchanged, but every concept lives several times longer than the sweep suggested, and the gap
between topic and the facts shrinks from about 40$\times$ to 5--25$\times$. Layer 14, the best layer of the sweep, is
not the peak for any concept.

\paragraph{The ordering survives controls.}
\Cref{tab:controls} repeats the sweep at layers 9, 14 and 18 of Mamba-130M under five controls. With two new seeds
(new prefixes and distractors) every layer-14 value stays within 15\% of the original. With cross-validation over
held-out templates, so that probes are tested on surface forms never seen in training, the facts fall slightly (city
10, number 5) and the ordering is unchanged; repetition of the 32 distinct number passages therefore did not inflate
them. A distractor stream with every paragraph mentioning an answer city or code number removed gives the same
values, so the distractor text did not interfere with or leak the facts. Only the number of classes changes the
picture. With every concept reduced to $K{=}2$, fact half-lives rise three- to four-fold (city $16\rightarrow56$,
number $7\rightarrow31$, and 53 at layer 18; binding $6\rightarrow23$), while topic rises to 396 and sentiment and
opinion stay at 171 and 79. Part of the gap thus came from facts having eight classes, but topic, sentiment and
opinion still outlast every fact at layer 14 with two classes each. Putting the stance last (\texttt{opinion\_end})
shortens the opinion half-life (45--51 vs.\ 80), so the trailing sentence in \texttt{opinion} did not handicap it.

In Mamba-2.8B (\cref{tab:controls28}, layers 28 and 41), held-out templates lower the half-lives by 20--55\% but keep
the ordering (layer 41: topic 3{,}110, sentiment 853, opinion 854, facts 80--202). With $K{=}2$, fact half-lives
rise two- to six-fold: at layer 41 \texttt{fact\_number} reaches 1{,}857 tokens, as long as opinion (1{,}878) and
longer than sentiment (1{,}136), while city and binding (283--559) stay below sentiment and opinion and topic exceeds
4{,}096. In the larger model, the gap between numbers and stance is therefore explained by the number of classes; the
gap between gist or stance and the other facts is not.

\begin{table}[t]
\centering
\small
\caption{Controls, Mamba-130M: half-life (tokens) of the SSM-state linear probe at layer 14 (\texttt{fact\_number}
at layer 18 in parentheses), 800 examples per concept. Held-out: cross-validation folds by passage template.
Cue-free: distractor paragraphs that mention an answer city or number removed. $K{=}2$: only the first two classes
of every concept.}
\label{tab:controls}
\setlength{\tabcolsep}{4pt}
\begin{tabular}{@{}lrrrrrr@{}}
\toprule
Concept & original & seed 1 & seed 2 & held-out templates & cue-free & $K{=}2$ \\
\midrule
\texttt{fact\_city}         & 16 & 15 & 14 & 10 & 14 & 56 \\
\texttt{fact\_binding}      & 6  & 6  & 6  & 5  & 4  & 23 \\
\texttt{fact\_binding\_bal} & -- & 8  & 7  & 4  & 6  & 21 \\
\texttt{fact\_number}       & 7 (10) & 7 (9) & 7 (10) & 5 (7) & 8 (10) & 31 (53) \\
\texttt{sentiment}          & 177 & 151 & 163 & 197 & 176 & 171 \\
\texttt{opinion}            & 81 & 80 & 82 & 58 & 88 & 79 \\
\texttt{opinion\_end}       & -- & 45 & 51 & 30 & 46 & 48 \\
\texttt{topic}              & 263 & 245 & 230 & 229 & 233 & 396 \\
\bottomrule
\end{tabular}
\end{table}

\begin{table}[t]
\centering
\small
\caption{Controls, Mamba-2.8B: half-life (tokens) of the SSM-state linear probe at layers 28 and 41. Original: every-layer
scan (\cref{sec:scaling}); held-out and $K{=}2$ as in \cref{tab:controls}.}
\label{tab:controls28}
\setlength{\tabcolsep}{4pt}
\begin{tabular}{@{}lrrrrrr@{}}
\toprule
& \multicolumn{3}{c}{Layer 28} & \multicolumn{3}{c}{Layer 41} \\
\cmidrule(lr){2-4}\cmidrule(lr){5-7}
Concept & original & held-out & $K{=}2$ & original & held-out & $K{=}2$ \\
\midrule
\texttt{fact\_city}         & 36 & 23 & 139 & 111 & 80 & 559 \\
\texttt{fact\_binding}      & 25 & 19 & 81 & 122 & 85 & 283 \\
\texttt{fact\_binding\_bal} & -- & 17 & 86 & -- & 131 & 424 \\
\texttt{fact\_number}       & 50 & 36 & 350 & 312 & 202 & 1857 \\
\texttt{sentiment}          & 397 & 345 & 397 & 1127 & 853 & 1136 \\
\texttt{opinion}            & 347 & 176 & 348 & 1878 & 854 & 1878 \\
\texttt{opinion\_end}       & -- & 100 & 197 & -- & 472 & 791 \\
\texttt{topic}              & ${>}4096$ & ${>}4096$ & ${>}4096$ & 3973 & 3110 & ${>}4096$ \\
\bottomrule
\end{tabular}
\end{table}

\paragraph{Memory lives in the state, not the residual stream.}
Probes on the residual stream at the current token lose every concept within 2--4 tokens (12 for topic at the last
layer), so long-range information is carried by the recurrent state and shows up in the layer output only briefly.

\paragraph{The representation drifts at most layers.}
At most layers of Mamba-130M, frozen $d{=}0$ probes fail within 2--15 tokens even where retrained probes succeed for
hundreds of tokens (e.g.\ topic, layer 14: 14 vs.\ 263). The concept persists, but its encoding changes as new
tokens arrive. A few layers are exceptions: at layer 17 of Mamba-130M the frozen probe keeps topic for 1{,}223 tokens,
and at layer 30 of Mamba-2.8B it keeps \texttt{fact\_number} for 977, opinion for 1{,}466 and topic for 1{,}585
(\cref{sec:scaling}).

\paragraph{Readable is not usable.}
The model answers city questions long after probes lose them: a batch-calibrated half-life of 492 tokens against 46
for the best probe layer (\cref{fig:probe-behav} shows layer 14). For numbers the gap nearly closes once every layer
is scanned (383 vs.\ 251). For binding, Mamba-130M's answers are at chance in the two-way readout even at $d{=}0$, so
its 512-token value only reflects memory of the two cities. Without calibration, the sentiment answer
half-life is 5 tokens instead of 215, because the model's label preference drifts with distance.

\begin{figure}[t]
\centering
\includegraphics[width=0.95\linewidth]{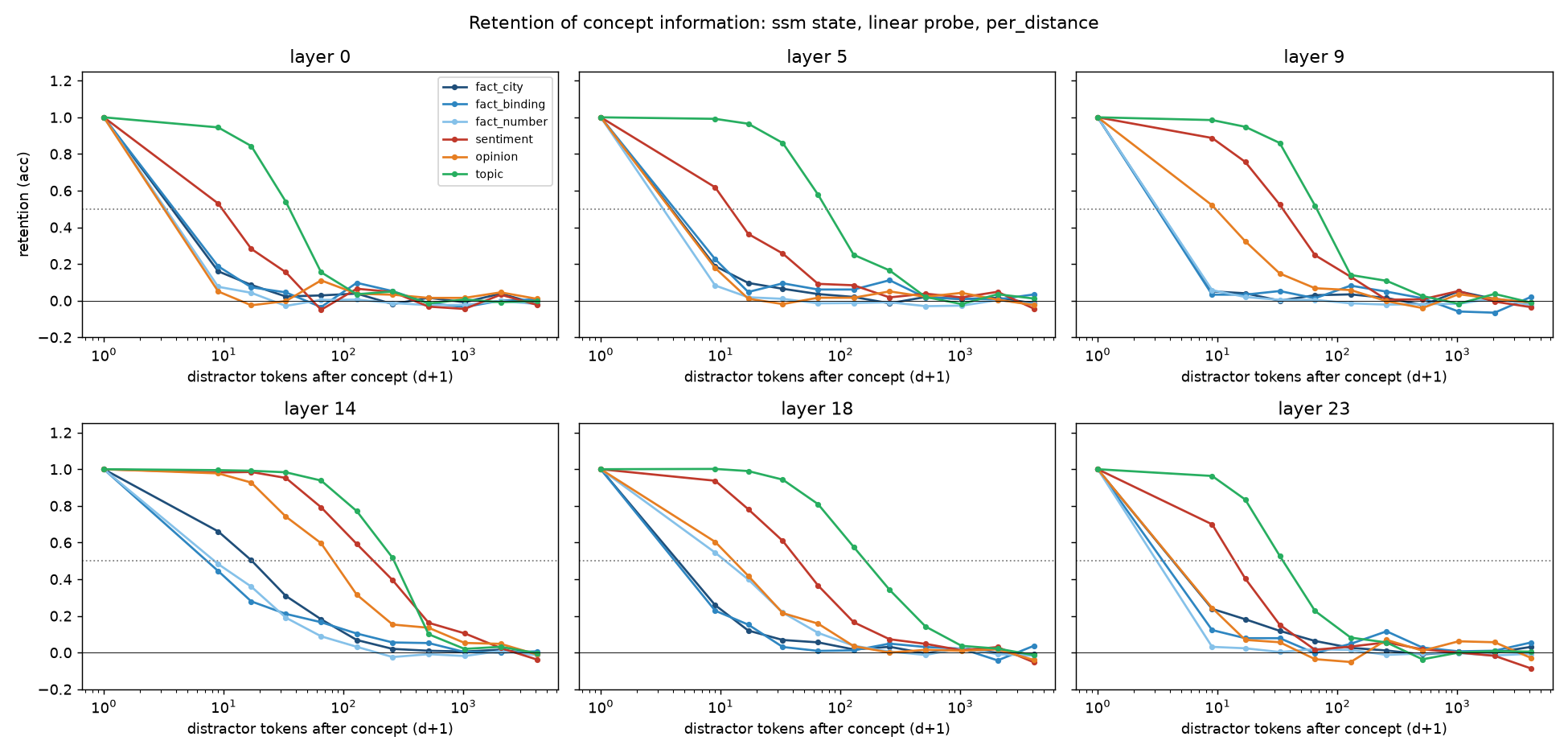}
\caption{Retention $r(d)$ of each concept in the SSM state of Mamba-130M by layer. The dotted line marks $r=0.5$.}
\label{fig:retention}
\end{figure}

\FloatBarrier
\section{Mechanism: buried, retrieved, or unspoken?}
\label{sec:mech}

Two explanations could reconcile short probe half-lives with long behavioral ones. Facts may be \emph{buried}:
present in the state but swamped by distractor-driven variance that a probe cannot separate from limited data.
Or the question may act as a \emph{key}, retrieving information stored in a form that is unreadable without it.

\paragraph{Design.} We regenerate each concept in \emph{matched groups} that share name, template, prefix and
distractor and differ only in the label (e.g.\ the same sentence with each of the eight cities), 1{,}600 examples per
concept. Cross-validation folds, the probes' inner validation split and the reduced training sets are all drawn by
whole groups, so test groups and their distractors are never seen in training. We report (i)~probe half-lives with
25\%, 50\% and 100\% of the training data; (ii)~probes after the appended question, on the SSM state (the same size as
the passive probe) and on the residual stream; (iii)~the size of the label's footprint in the state relative to total
state variance (SNR), against the value expected with no label signal; and (iv)~the batch-calibrated answer. Because
each training set contains every distractor with every label, the probe can isolate the label direction more easily
than in \cref{sec:main}; we compare concepts within this design only. Mamba-130M is probed at layers 9, 14 and 18 and
Mamba-2.8B at its probe memory layers 28 and 41.

\begin{table}[t]
\centering
\small
\caption{Mechanism experiments, Mamba-130M (1{,}600 matched examples per concept). Probe half-lives (tokens) on the
state before the question with 25\% and 100\% of training data, and on the state (q-SSM) and residual stream (q-res)
after the question; last column: batch-calibrated answer.}
\label{tab:mech}
\setlength{\tabcolsep}{4pt}
\begin{tabular}{@{}lrrrrrrrrr@{}}
\toprule
& \multicolumn{4}{c}{Layer 14} & \multicolumn{4}{c}{Layer 18} & \\
\cmidrule(lr){2-5}\cmidrule(lr){6-9}
Concept & 25\% & 100\% & q-SSM & q-res & 25\% & 100\% & q-SSM & q-res & Behav. \\
\midrule
\texttt{fact\_city}    & 157 & 196 & 60   & 39   & 17  & 27  & 72   & 279  & 479 \\
\texttt{fact\_binding} & 188 & 247 & 93   & 73   & 33  & 41  & 130  & 452  & 663 \\
\texttt{fact\_number}  & 137 & 157 & 68   & 8    & 184 & 225 & 201  & 450  & 414 \\
\texttt{sentiment}     & 407 & 563 & 1995 & 1603 & 104 & 189 & 1493 & 1138 & 152 \\
\texttt{opinion}       & 341 & 476 & 1626 & 1016 & 46  & 84  & 1106 & 563  & 54  \\
\texttt{topic}         & 460 & 706 & 1576 & 1059 & 510 & 789 & 1765 & 839  & 163 \\
\bottomrule
\end{tabular}
\end{table}

\begin{table}[t]
\centering
\small
\caption{Mechanism experiments, Mamba-2.8B (1{,}600 matched examples per concept), at the two probe memory layers.
Columns as in \cref{tab:mech}. ${>}4096$: never fell to half within the tested range; n/d: not decodable at $d{=}0$.}
\label{tab:mech28}
\setlength{\tabcolsep}{3.5pt}
\begin{tabular}{@{}lrrrrrrrrr@{}}
\toprule
& \multicolumn{4}{c}{Layer 28} & \multicolumn{4}{c}{Layer 41} & \\
\cmidrule(lr){2-5}\cmidrule(lr){6-9}
Concept & 25\% & 100\% & q-SSM & q-res & 25\% & 100\% & q-SSM & q-res & Behav. \\
\midrule
\texttt{fact\_city}    & ${>}4096$ & ${>}4096$ & ${>}4096$ & 26  & 1721      & 2570      & 2565      & 2983 & 1304 \\
\texttt{fact\_binding} & 619       & ${>}4096$ & 369       & 27  & 1305      & 1356      & 1692      & 1879 & 1285 \\
\texttt{fact\_number}  & ${>}4096$ & ${>}4096$ & ${>}4096$ & 10  & 2941      & ${>}4096$ & ${>}4096$ & 2778 & 2581 \\
\texttt{sentiment}     & ${>}4096$ & ${>}4096$ & ${>}4096$ & 528 & ${>}4096$ & ${>}4096$ & ${>}4096$ & 1838 & 804 \\
\texttt{opinion}       & ${>}4096$ & ${>}4096$ & ${>}4096$ & 376 & ${>}4096$ & ${>}4096$ & ${>}4096$ & 2293 & 404 \\
\texttt{topic}         & ${>}4096$ & ${>}4096$ & ${>}4096$ & 975 & ${>}4096$ & ${>}4096$ & ${>}4096$ & 1676 & n/d \\
\bottomrule
\end{tabular}
\end{table}

\begin{figure}[t]
\centering
\includegraphics[width=\linewidth]{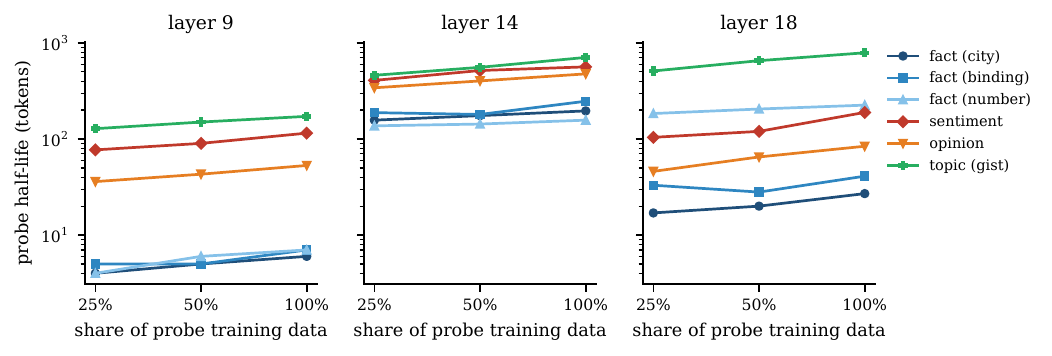}
\caption{Probe half-life vs.\ share of probe training data (Mamba-130M, matched design). Continued growth indicates
information that is present but hard to separate from distractor variance.}
\label{fig:scaling}
\end{figure}

\paragraph{Concepts are buried, not lost.}
In Mamba-130M the probe half-life grows with training data for every concept at layers 14 and 18 and has not
saturated (\cref{fig:scaling}; e.g.\ topic at layer 14: $460\rightarrow557\rightarrow706$, \texttt{fact\_city}
$157\rightarrow175\rightarrow196$). At layer 9 the passive probe stays at 4--7 tokens for facts regardless of data.
The ordering of \cref{sec:main} is preserved in this design (layer 14: topic 706, sentiment 563, opinion 476, facts
157--247). In Mamba-2.8B the matched probes change the picture: at layer 28 every concept, facts included, stays
decodable at half its initial level beyond 4{,}096 tokens, for most concepts even with a quarter of the training
data, and at layer 41 facts last 1{,}300--2{,}600 tokens and the others beyond 4{,}096 (\cref{tab:mech28}). The
main-sweep fact half-lives of 2.8B (84--284 tokens) therefore measure how hard the label is to separate from distractor
variance with unpaired training data, not its absence from the state. The label's footprint is tiny: its share of
state variance at $d{=}1024$ is $10^{-6}$--$10^{-4}$ in 130M and $4\times10^{-5}$--$5\times10^{-3}$ in 2.8B, and the
amplitude of the label signal halves within 2--27 tokens in 130M (4--265 in 2.8B), far sooner than the probes lose
it.

\begin{figure}[t]
\centering
\includegraphics[width=\linewidth]{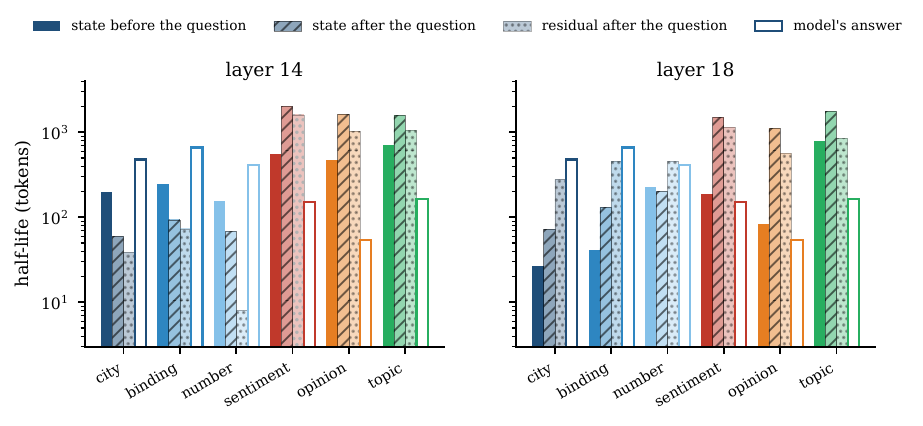}
\caption{Probes on the state before and after the question, on the residual stream after the question, and the
model's answer (Mamba-130M, matched design). For gist and stance, the post-question state outlasts both the state
before it and the model's answers; for facts, the residual stream after the question at layer 18 approaches the
behavioral half-life.}
\label{fig:query}
\end{figure}

\paragraph{What reading the question does.}
For sentiment, opinion and topic, the state of Mamba-130M after the question is readable for 1{,}100--2{,}000 tokens
at layers 14 and 18, two to thirteen times longer than the state before it, and far beyond the model's answers
(54--163 tokens; \cref{fig:query}). Reading the question thus makes these concepts easier to decode from a vector
of the same size, as if the question acted as a key. For facts the picture is different. At layer 14 the state
after the question is \emph{less} readable than before it (60--93 vs.\ 157--247 tokens); at layer 18 the question
helps for cities and bindings ($27\rightarrow72$, $41\rightarrow130$) but not for numbers; and the residual stream
after the question at layer 18 reaches 279--520 tokens, close to the behavioral half-lives (414--663). Facts become
readable mainly in the layer output at a later layer, as the answer is formed, which matches the causal results of
\cref{sec:causal}: in Mamba-130M the answer depends on the state of layer 20. In Mamba-2.8B the post-question state
at layer 41 is readable about as long as the state before it (\cref{tab:mech28}).

\paragraph{Behavior understates memory for gist and stance.}
For sentiment, opinion and topic the post-question readouts outlast the model's answers by an order of magnitude,
and Mamba-130M answers these questions poorly even at $d=0$ (accuracy 0.56 for opinion and 0.39 for topic). Its
behavioral half-life for them reflects how well it can \emph{express} the information, not how long it keeps it.
Prompting does not help at this size: with four solved examples before each passage, Mamba-130M answers every concept
less accurately than zero-shot (topic 0.19, sentiment 0.53) and its fact half-lives fall from about 400 to 40--70
tokens, presumably because the demonstrations add competing labels to the state. Mamba-2.8B behaves the same way:
with four demonstrations its fact half-lives fall from 1{,}400--2{,}600 to 40--80 tokens, its stance answers become
more accurate at $d{=}0$ (0.92--0.96) but fade within about five tokens, and it still cannot name the topic (accuracy
0.24). Prompting therefore cannot test the verbalization account in these models; it remains an interpretation of the
post-question readouts.

\begin{figure}[t]
\centering
\begin{subfigure}{0.86\linewidth}
  \centering
  \includegraphics[width=\linewidth]{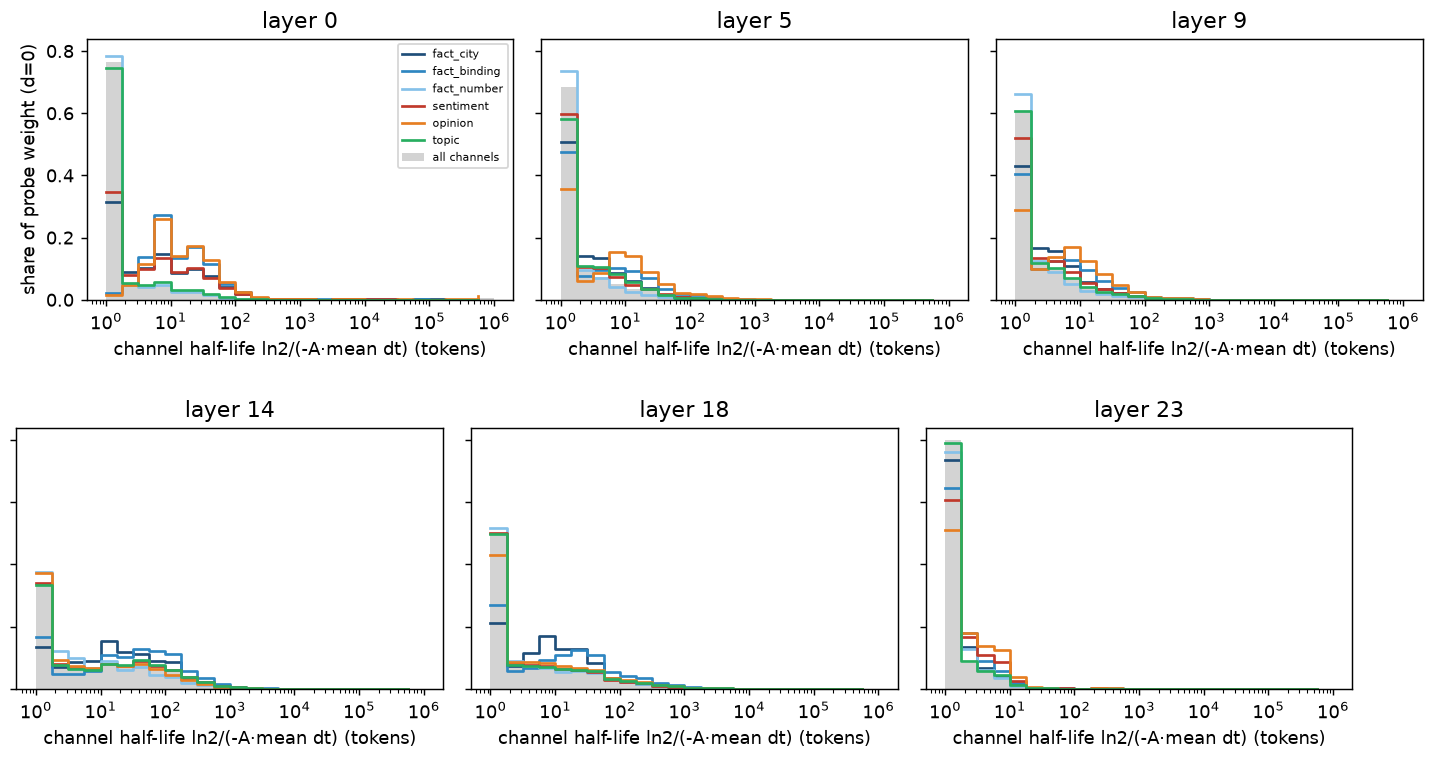}
  \caption{Probes trained at $d{=}0$, six layers.}
  \label{fig:timescale0}
\end{subfigure}

\vspace{4pt}
\begin{subfigure}{0.86\linewidth}
  \centering
  \includegraphics[width=\linewidth]{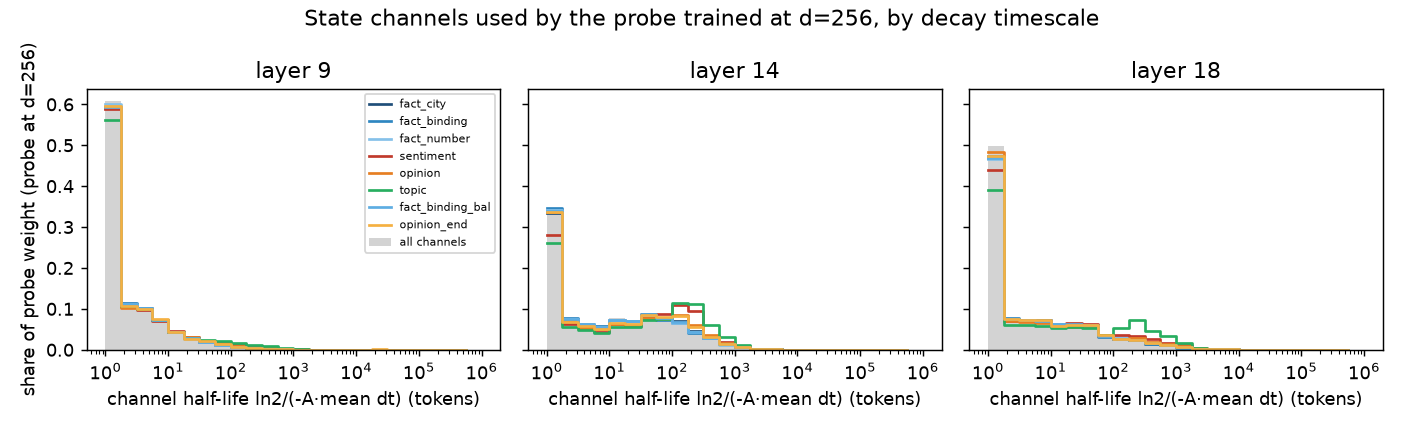}
  \caption{Probes trained at $d{=}256$, layers 9, 14 and 18.}
  \label{fig:timescale256}
\end{subfigure}
\caption{Share of probe weight by intrinsic channel half-life, per concept and layer (Mamba-130M). Grey:
distribution of all channels.}
\label{fig:timescale}
\end{figure}

\paragraph{Channel timescales.}
Each state channel $(d,n)$ has an intrinsic half-life $\ln 2/(-A_{dn}\,\bar\Delta_d)$ under the mean step size on
distractor text \citep[cf.\ local vs.\ global channels in][]{ye2025longmamba}. \Cref{fig:timescale0} relates these
timescales to the weight each $d{=}0$ probe places on each channel. The probe memory layer stands out in its channel
population: at layer 14 only about a third of channels have an intrinsic half-life of 1--2 tokens, versus 60--80\%
in every other probed layer. However, the more specific hypothesis that long-lived concepts rely on slower channels
is not supported at $d{=}0$: at layer 14 the fact probes place at least as much weight on 10--300-token channels as
the topic probe does. Probes trained at $d{=}256$ do show the expected difference (\cref{fig:timescale256}): at layers 14
and 18 the topic probe, and to a lesser degree the sentiment probe, place more weight than the fact probes on
channels with intrinsic half-lives of 100--1{,}000 tokens, while the fact probes follow the distribution of all
channels; at layer 9 every probe follows it. Where a concept is written at $d{=}0$ does not predict how long it
lasts, but the channels that carry it at long distance are slower for gist than for facts.

\section{Scaling across model size}
\label{sec:scaling}

We repeat the main protocol (\cref{sec:main}) on Mamba-370M, 790M and 1.4B (48 layers each; probed layers
\{0,9,19,28,38,47\}) and Mamba-2.8B (64 layers; \{0,13,25,38,50,63\}). Because the high-memory layers turn out to be
narrow, we add layer scans: every third layer from 14 to 34 of 1.4B for \texttt{fact\_city}, \texttt{fact\_number} and
topic, and every layer from 19 to 44 of 2.8B (30--70\% of depth) for all six concepts. Mamba-130M was scanned at every
layer (\cref{sec:main}).

\begin{figure}[t]
\centering
\includegraphics[width=\linewidth]{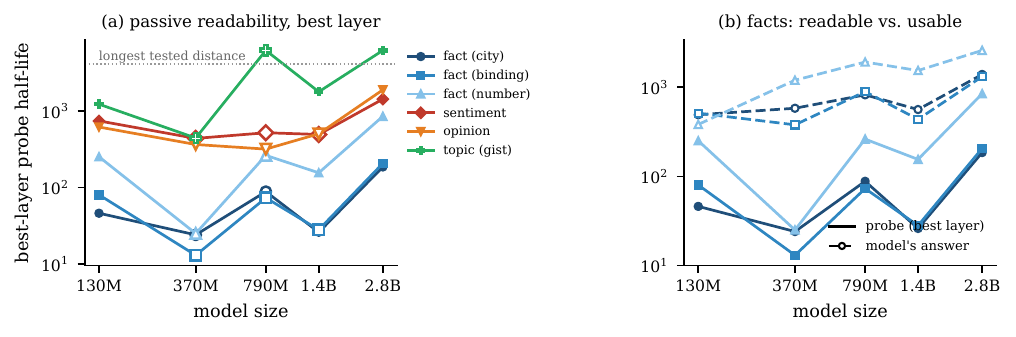}
\caption{(a) Best-layer probe half-life vs.\ model size, using layer scans where available; hollow markers: six-layer
sweep only (lower bounds). (b) For facts, best-layer probe half-life (solid) vs.\ the model's batch-calibrated answer
(dashed).}
\label{fig:size}
\end{figure}

\paragraph{The probe ordering is preserved at every size.}
At the best layer, topic is the most persistent concept in all five models, and in the two models scanned at every
layer the order is topic, then sentiment and opinion, then \texttt{fact\_number}, then binding and city
(\cref{tab:scaling}, \cref{fig:size}a). In Mamba-2.8B, topic stays above half its initial level beyond 4{,}096 tokens,
opinion lasts 1{,}878 tokens, sentiment 1{,}421, \texttt{fact\_number} 847, \texttt{fact\_binding} 206 and
\texttt{fact\_city} 185.

\begin{figure}[t]
\centering
\includegraphics[width=\linewidth]{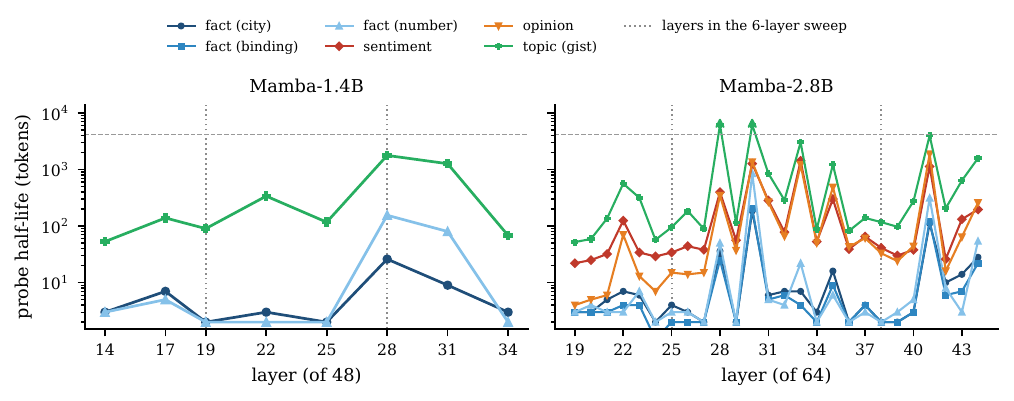}
\caption{Layer scans of Mamba-1.4B (every third layer) and Mamba-2.8B (every layer from 19 to 44), SSM state, linear
probe. Long memories sit in a band (1.4B, layers 28--31) or in single layers (2.8B: 28, 30, 33, 35, 41) that
alternate with layers that forget quickly. Dotted lines: layers probed by the six-layer sweep; in 2.8B they fall on
troughs. Arrows mark censored values (${>}4096$ tokens).}
\label{fig:dense}
\end{figure}

\paragraph{Long passive memories live in a few narrow layers.}
In Mamba-2.8B, layers 28, 30, 33, 35 and 41 hold the longest memories, and the layers between them (27, 29, 32, 34
and 36--40) forget within a few tokens for facts and within about 30--300 tokens for gist and stance
(\cref{fig:dense}). Layer 30 is the peak for the facts (\texttt{fact\_city} 185, \texttt{fact\_binding} 206,
\texttt{fact\_number} 847), layer 33 for sentiment (1{,}421), layer 41 for opinion (1{,}878) and layers 28 and 30 for
topic (${>}4096$). The frozen $d{=}0$ probe also persists at these layers (layer 30: \texttt{fact\_number} 977, opinion
1{,}466, topic 1{,}585; layer 41: \texttt{fact\_city} 130, \texttt{fact\_binding} 157, topic 1{,}121), so the encoding
there is stable as well as long-lived. In 1.4B, scanned every third layer, a band at layers 28--31 holds topic for
1{,}264--1{,}771 tokens and \texttt{fact\_number} for 80--155.

\paragraph{Sparse layer sampling underestimates memory.}
The six-layer sweep of 2.8B happened to probe layers 25 and 38, troughs between the memory layers, and reported a best
topic half-life of 114 tokens where the every-layer scan finds ${>}4096$. An earlier scan of every third layer (19,
22, \dots, 44) missed layers 30 and 33 and underestimated the best \texttt{fact\_number}, \texttt{fact\_binding},
\texttt{fact\_city} and sentiment half-lives by factors of 3.0, 2.5, 1.8 and 1.2. In 130M, the six-layer sweep
underestimated them 3--25-fold. Values for 370M--1.4B, which were sampled more sparsely, should be read as lower
bounds.

\paragraph{Scaling of passive memory.}
Only the two models scanned at every layer are directly comparable. Between them, best-layer half-lives grow two- to
four-fold from 130M to 2.8B: \texttt{fact\_city} $46\rightarrow185$, \texttt{fact\_binding} $80\rightarrow206$,
\texttt{fact\_number} $251\rightarrow847$, sentiment $738\rightarrow1421$, opinion $614\rightarrow1878$ and topic
$1220\rightarrow{>}4096$. The sparsely sampled intermediate sizes fall in between or below (\cref{fig:size}a), and the
dip at 1.4B may reflect sampling rather than the model. The median over the six coarse layers barely changes with size
(topic 71, 78, 93, 69, 48), because most layers forget quickly.

\paragraph{Usable memory grows with size.}
The batch-calibrated half-life for \texttt{fact\_number} rises from
383 tokens (130M) to 1{,}201, 1{,}922, 1{,}543 and 2{,}597 (2.8B), and for \texttt{fact\_city} from 492 to 1{,}395
(\cref{tab:scaling}). \Cref{sec:behavior} examines the 2.8B answers in detail.

\begin{table}[t]
\centering
\footnotesize
\caption{Best-layer SSM-state half-life (linear probe, tokens; 95\% CI) and the model's batch-calibrated answer, by
model size. $^{s}$: every-layer scan (130M: all layers; 2.8B: layers 19--44); $^{d}$: scan of every third layer; other
values from the six-layer sweep and therefore lower bounds. ${>}4096$: never fell to half within the tested range.
For binding, see \cref{tab:behavior} for the two-way readout.}
\label{tab:scaling}
\setlength{\tabcolsep}{2.3pt}
\begin{tabular}{@{}llrrrrr@{}}
\toprule
& & 130M & 370M & 790M & 1.4B & 2.8B \\
\midrule
\multirow{2}{*}{\texttt{fact\_city}} & probe & 46$^{s}$ {\tiny[37,57]} & 24 {\tiny[21,27]} & 88 {\tiny[75,101]} & 26$^{d}$ {\tiny[24,29]} & 185$^{s}$ {\tiny[162,214]} \\
 & answer & 492 {\tiny[433,554]} & 582 {\tiny[492,664]} & 823 {\tiny[730,920]} & 563 {\tiny[481,634]} & 1395 {\tiny[1254,1602]} \\
\multirow{2}{*}{\texttt{fact\_binding}} & probe & 80$^{s}$ {\tiny[31,108]} & 13 {\tiny[10,19]} & 73 {\tiny[54,107]} & 28 {\tiny[24,34]} & 206$^{s}$ {\tiny[167,266]} \\
 & answer & 512 {\tiny[384,724]} & 379 {\tiny[260,531]} & 894 {\tiny[739,1084]} & 437 {\tiny[351,537]} & 1321 {\tiny[1103,1487]} \\
\multirow{2}{*}{\texttt{fact\_number}} & probe & 251$^{s}$ {\tiny[216,298]} & 25 {\tiny[22,29]} & 262 {\tiny[233,296]} & 155$^{d}$ {\tiny[136,173]} & 847$^{s}$ {\tiny[754,978]} \\
 & answer & 383 {\tiny[337,440]} & 1201 {\tiny[1122,1270]} & 1922 {\tiny[1799,2067]} & 1543 {\tiny[1448,1650]} & 2597 {\tiny[2530,2649]} \\
\multirow{2}{*}{\texttt{sentiment}} & probe & 738$^{s}$ {\tiny[607,902]} & 436 {\tiny[389,503]} & 517 {\tiny[446,632]} & 491 {\tiny[433,584]} & 1421$^{s}$ {\tiny[1223,1707]} \\
 & answer & 215 {\tiny[87,446]} & 478 {\tiny[382,591]} & 570 {\tiny[433,676]} & 405 {\tiny[347,494]} & 823 {\tiny[605,1091]} \\
\multirow{2}{*}{\texttt{opinion}} & probe & 614$^{s}$ {\tiny[495,748]} & 363 {\tiny[334,396]} & 316 {\tiny[250,381]} & 501 {\tiny[443,615]} & 1878$^{s}$ {\tiny[1537,2627]} \\
 & answer & 100 {\tiny[4,724]} & 64 {\tiny[7,314]} & 319 {\tiny[167,1218]} & 577 {\tiny[190,805]} & 627 {\tiny[244,1128]} \\
\multirow{2}{*}{\texttt{topic}} & probe & 1220$^{s}$ {\tiny[1130,1307]} & 441 {\tiny[412,474]} & ${>}4096$ & 1771$^{d}$ {\tiny[1570,2048]} & ${>}4096^{s}$ \\
 & answer & 106 {\tiny[49,1286]} & 51 {\tiny[42,60]} & 41 {\tiny[31,55]} & 59 {\tiny[42,84]} & n/d \\
\midrule
\multicolumn{2}{@{}l}{Best probe layers (rel.\ depth)} & 12--20 (.52--.87) & 19--28 (.40--.60) & 19 (.40) & 28 (.60) & 28--41 (.44--.65) \\
\multicolumn{2}{@{}l}{Median over 6 coarse layers, topic} & 71 & 78 & 93 & 69 & 48 \\
\multicolumn{2}{@{}l}{Answer acc.\ $d{=}0$, binding} & .51 & .60 & .65 & .69 & .73 \\
\multicolumn{2}{@{}l}{Answer acc.\ $d{=}0$, sent./opin./topic} & .78/.56/.39 & .99/.68/.56 & .96/.63/.49 & .99/.69/.54 & 1.0/.80/.27 \\
\bottomrule
\end{tabular}

\vspace{2pt}
{\scriptsize n/d: not decodable at $d{=}0$ (answer accuracy 0.27, chance 0.25). 2.8B answers are from the rerun with
$d\in\{1,2,4\}$ added (\cref{sec:behavior}).}
\end{table}

\begin{figure}[t]
\centering
\includegraphics[width=\linewidth]{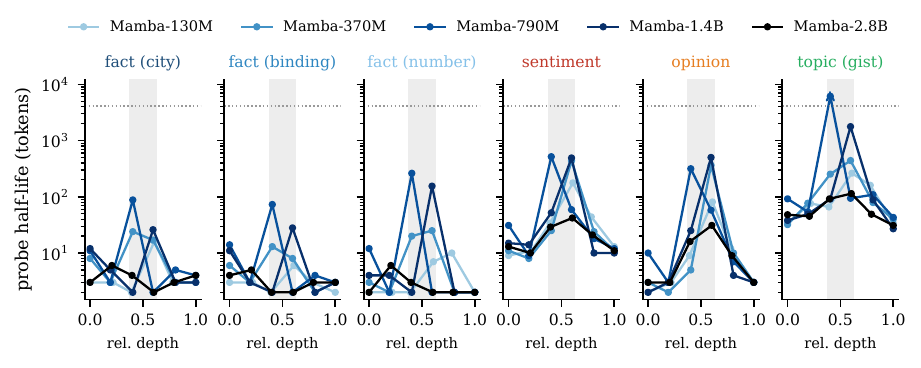}
\caption{Probe half-life by relative depth for each concept and model size, six-layer sweep (SSM state, linear
probe). The arrow marks a censored value (${>}4096$ tokens). Coarse sampling can miss narrow memory layers; see
\cref{fig:dense}.}
\label{fig:depth}
\end{figure}

\FloatBarrier
\section{What the model's answers remember (Mamba-2.8B)}
\label{sec:behavior}

\Cref{tab:behavior} gives the behavioral half-lives of Mamba-2.8B under all readouts, from a rerun with 800 examples
per concept and the two control concepts.

\begin{table}[t]
\centering
\small
\caption{Behavioral half-lives of Mamba-2.8B (tokens; 95\% CI) under each readout, with answer accuracy at $d{=}0$ in
parentheses. Two-way: target city vs.\ the other city in the passage (chance 0.5). n/d: not decodable at $d{=}0$.}
\label{tab:behavior}
\footnotesize
\setlength{\tabcolsep}{3pt}
\begin{tabular}{@{}lllll@{}}
\toprule
Concept & Raw & Batch-calibrated & Content-free calibrated & Two-way \\
\midrule
\texttt{fact\_number}      & 2281 {\scriptsize[2199,2372]} (1.00) & 2597 {\scriptsize[2530,2649]} (1.00) & 2599 {\scriptsize[2544,2657]} (1.00) & -- \\
\texttt{fact\_city}        & 852 {\scriptsize[721,1017]} (1.00)   & 1395 {\scriptsize[1254,1602]} (.99)  & 1407 {\scriptsize[1263,1588]} (1.00) & -- \\
\texttt{fact\_binding}     & 577 {\scriptsize[475,735]} (.90)     & 1321 {\scriptsize[1103,1487]} (.73)  & 1220 {\scriptsize[1024,1389]} (.75)  & 320 {\scriptsize[251,413]} (.90) \\
\texttt{fact\_binding\_bal}& 503 {\scriptsize[423,602]} (.85)     & 1269 {\scriptsize[1012,1523]} (.72)  & 1032 {\scriptsize[798,1251]} (.75)   & 247 {\scriptsize[176,353]} (.85) \\
\texttt{sentiment}         & 378 {\scriptsize[229,660]} (.99)     & 823 {\scriptsize[605,1091]} (1.00)   & 489 {\scriptsize[381,738]} (.99)     & -- \\
\texttt{opinion}           & n/d (.51)                             & 627 {\scriptsize[244,1128]} (.80)    & 1117 {\scriptsize[673,1526]} (.74)   & -- \\
\texttt{opinion\_end}      & n/d (.52)                             & 927 {\scriptsize[407,1304]} (.79)    & 1140 {\scriptsize[416,1405]} (.78)   & -- \\
\texttt{topic}             & n/d (.22)                             & n/d (.27)                            & n/d (.29)                            & -- \\
\bottomrule
\end{tabular}
\end{table}

\paragraph{In behavior, facts outlast sentiment and stance.}
Under either calibration, the model keeps half its chance-corrected accuracy on \texttt{fact\_number} for about
2{,}600 tokens and on \texttt{fact\_city} for about 1{,}400, longer than sentiment (489--823) and opinion
(627--1{,}140). Topic cannot be named even at $d{=}0$ (accuracy 0.27, chance 0.25), although probes find it in the
state beyond 4{,}096 tokens. The behavioral ordering is thus roughly the reverse of the probe ordering.

\paragraph{Binding fades much sooner than the cities.}
The 8-way binding half-life (1{,}000--1{,}300 tokens after calibration) mostly measures whether the model still
favors the two cities that were named. The two-way readout, which asks only which of those two cities belongs to the
asked-about relative, falls to half within 320 tokens, and within 247 when the asked-about relative is drawn from
either side of the pair. The female-target convention of the original concept therefore made binding look somewhat
easier, and both calibrations lower $d{=}0$ accuracy on the 8-way binding readout (0.90 to 0.73--0.75), so we report
the two-way value as the binding half-life.

\paragraph{Calibration matters, in both directions.}
For facts, the two calibrations agree within their confidence intervals. For sentiment and opinion they do not:
batch calibration gives a longer sentiment half-life than content-free calibration (823 vs.\ 489) and a shorter
opinion half-life (627 vs.\ 1{,}117). Without calibration the model answers \textit{support} or \textit{oppose} almost
regardless of the passage (accuracy 0.51), so stance half-lives exist only after calibration, and their value depends
on the method. Placing the stance last (\texttt{opinion\_end}) does not change the result (1{,}140 vs.\ 1{,}117 with
content-free calibration).

\paragraph{Comparison with a Transformer.}
We run the same protocol on Pythia \citep{biderman2023pythia}, Transformers trained on the same Pile data with the
same tokenizer as Mamba-1. Pythia has a 2{,}048-token context, so distances stop at 1{,}856 and long half-lives are
censored at ${>}1856$; a Transformer also keeps every past token in its key--value cache, so its memory is limited by
retrieval rather than by compression. \Cref{tab:pythia} compares models of similar size. At the smallest size Mamba
answers city questions longer (492 vs.\ 136 tokens) but numbers shorter (383 vs.\ 1{,}306). From about 400M
parameters on, Pythia's fact answers last at least as long as Mamba's and reach the end of its context at 1.4B and
2.8B. The largest difference is binding: in the balanced two-way readout, Pythia-2.8B keeps the right city for about
1{,}750 tokens, Mamba-2.8B for 247. (Pythia-1.4B reaches only 321 tokens, and with the female-target convention
both Pythia models exceed 1{,}856, so that convention helps a Transformer even more than Mamba.) Topic answers are
better at $d{=}0$ in Pythia (accuracy 0.49--0.81) but fade within about 50--90 tokens. Probes on Pythia's residual
stream at the current token lose every concept within 0--15 tokens, as expected for a model that keeps its memory in
the cache rather than in a state.

\begin{table}[t]
\centering
\small
\caption{Behavioral half-lives (tokens, batch-calibrated; binding: balanced two-way readout) of Mamba and Pythia models
of similar size. Pythia distances stop at 1{,}856 (2{,}048-token context); Mamba's at 4{,}096. Accuracy at $d{=}0$ in
parentheses where below 0.9. n/d: not decodable at $d{=}0$; --: not measured.}
\label{tab:pythia}
\setlength{\tabcolsep}{3pt}
\begin{tabular}{@{}lllllllll@{}}
\toprule
& \multicolumn{2}{c}{$\sim$150M} & \multicolumn{2}{c}{$\sim$400M} & \multicolumn{2}{c}{1.4B} & \multicolumn{2}{c}{2.8B} \\
\cmidrule(lr){2-3}\cmidrule(lr){4-5}\cmidrule(lr){6-7}\cmidrule(lr){8-9}
Concept & Mamba & Pythia & Mamba & Pythia & Mamba & Pythia & Mamba & Pythia \\
\midrule
\texttt{fact\_city}   & 492 & 136 & 582 & 1330 & 563 & ${>}1856$ & 1395 & ${>}1856$ \\
\texttt{fact\_number} & 383 & 1306 & 1201 & ${>}1856$ & 1543 & ${>}1856$ & 2597 & ${>}1856$ \\
binding (two-way)     & n/d & n/d & -- & 95 (.59) & -- & 321 (.84) & 247 (.85) & 1747 (.82) \\
\texttt{sentiment}    & 215 (.78) & 32 (.83) & 478 & ${>}1856$ & 405 & 1553 & 823 & 570 \\
\texttt{opinion}      & 100 (.56) & 8 (.58) & 64 (.68) & ${>}1856$ (.56) & 577 (.69) & ${>}1856$ (.63) & 627 (.80) & ${>}1856$ (.82) \\
\texttt{topic}        & 106 (.39) & 47 (.81) & 51 (.56) & 70 (.74) & 59 (.54) & 47 (.54) & n/d & 48 (.49) \\
\bottomrule
\end{tabular}
\end{table}

\section{Causal test: which layer does the answer use?}
\label{sec:causal}

\begin{figure}[t]
\centering
\includegraphics[width=\linewidth]{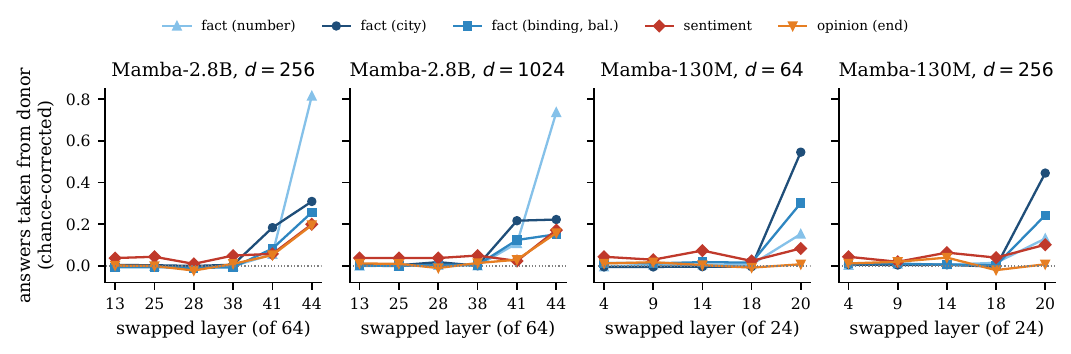}
\caption{Share of answers taken from the donor after swapping one layer's SSM state, chance-corrected as
(rate $-1/K$)/($1-1/K$). In both models a single late layer (44 of 64; 20 of 24) carries the factual answer; the
middle probe memory layers we swapped (28 and 41; 9, 14 and 18) carry little or none of it.}
\label{fig:ablation}
\end{figure}

Probes show where a concept can be read; they do not show where the model reads it. We therefore swap the SSM state
of single layers between examples right before the question and measure how often the model's answer follows the
donor (\cref{tab:swap}, \cref{fig:ablation}). In Mamba-2.8B we test layers 13 (early), 25 and 38 (the probe troughs),
28 and 41 (two probe memory layers) and 44, plus the pairs 28+41 and 25+38; in Mamba-130M layers 4, 9, 14 (the best
layer of the six-layer sweep), 18 and 20, plus the block 9+14+18. These layers were chosen before the every-layer
scans; layers 12, 16 and 17 of 130M and 33 and 35 of 2.8B, which the scans later identified as memory layers, were not
swapped individually.

\begin{table}[t]
\centering
\small
\caption{State swaps in Mamba-2.8B. Clean answer accuracy (batch-calibrated) and the donor rate after swapping one
layer's SSM state with another example's: the share of answers that match the donor's label. Controls: largest donor
rate over layers 13, 25 and 38. Baseline donor rate is about $0.125$ for facts ($K{=}8$) and $0.5$ for sentiment and
opinion ($K{=}2$).}
\label{tab:swap}
\setlength{\tabcolsep}{3.5pt}
\begin{tabular}{@{}lrrrrrrrrrr@{}}
\toprule
& \multicolumn{5}{c}{$d=256$} & \multicolumn{5}{c}{$d=1024$} \\
\cmidrule(lr){2-6}\cmidrule(lr){7-11}
Concept & clean & ctrl & L28 & L41 & L44 & clean & ctrl & L28 & L41 & L44 \\
\midrule
\texttt{fact\_number}       & .995 & .124 & .124 & .174 & \textbf{.839} & .945 & .126 & .128 & .220 & \textbf{.770} \\
\texttt{fact\_city}         & .819 & .130 & .125 & .286 & \textbf{.396} & .634 & .129 & .141 & .315 & \textbf{.320} \\
\texttt{fact\_binding}      & .670 & .136 & .126 & .226 & \textbf{.385} & .481 & .139 & .134 & .249 & \textbf{.306} \\
\texttt{fact\_binding\_bal} & .590 & .120 & .117 & .198 & \textbf{.350} & .456 & .129 & .130 & .234 & \textbf{.258} \\
\texttt{sentiment}          & .851 & .525 & .505 & .529 & \textbf{.600} & .730 & .525 & .519 & .512 & \textbf{.586} \\
\texttt{opinion}            & .681 & .507 & .481 & .487 & \textbf{.606} & .630 & .512 & .517 & .499 & \textbf{.609} \\
\texttt{opinion\_end}       & .710 & .505 & .489 & .526 & \textbf{.598} & .642 & .507 & .495 & .515 & \textbf{.579} \\
\bottomrule
\end{tabular}
\end{table}

\paragraph{A single late layer carries factual answers.}
Swapping layer 44 of Mamba-2.8B makes the model report the donor's code number for 84\% of answers at $d{=}256$ and
77\% at $d{=}1024$, and its own accuracy falls from 0.95 to 0.26. For cities and bindings the effect is smaller but
clear (donor rates 0.26--0.40 against a baseline of 0.125). In Mamba-130M the corresponding layer is 20 of 24: swapping
it moves 60\% of city answers to the donor at $d{=}64$ and 52\% at $d{=}256$. Layer 44 of 2.8B is not a probe memory
layer for any concept (\texttt{fact\_number} 54 tokens, \texttt{fact\_city} 28); layer 20 of 130M is the best probe
layer for cities (46 tokens) but for no other concept.

\paragraph{The probe memory layers are not what the answer reads.}
Swapping layer 28 of 2.8B, or layer 14 or the block 9+14+18 of 130M, changes no answers beyond baseline for any
concept, even though layer 28 is one of the best probe layers of 2.8B and topic, sentiment and opinion stay readable
at layers 14 and 18 of 130M for hundreds of tokens. Layer 41 of 2.8B is a partial
exception: its swap moves 17--32\% of fact answers, and its share grows with distance while layer 44's shrinks (for
\texttt{fact\_city}, 0.19 vs.\ 0.57 at $d{=}64$ and 0.32 vs.\ 0.32 at $d{=}1024$), consistent with layer 41 holding
older information and layer 44 more recent information. The probe troughs, layers 25 and 38, have no effect in any
condition, in agreement with the probes.

\paragraph{Some layers are needed without carrying the answer.}
Swapping layer 28 lowers binding accuracy (0.67 to 0.59 at $d{=}256$; 0.48 to 0.38 at $d{=}1024$) without moving
answers to the donor. Zeroing a layer can also cost accuracy without swapping it doing so (e.g.\ layer 28 for
\texttt{fact\_number}: 0.95 to 0.83 when zeroed, no change when swapped), which reflects the damage done by an
out-of-distribution state rather than lost content; we therefore treat swaps as the primary test.

\paragraph{Layer 44 is a single layer, and the middle layers hold the entity.}
\Cref{tab:blocks} adds swaps of layers 42--55 one at a time and of contiguous blocks. None of layers 42, 43, 45--48,
50 or 55 changes any answer (largest donor rate 0.14 for facts), and swapping the block 44--47 has about the same
effect as layer 44 alone, so the late answer layer is a single layer rather than a band. The block 39--43 carries a
moderate share of city answers (donor rate 0.27 at $d{=}256$, 0.33 at $d{=}1024$). The block 26--30 behaves
differently. Swapping it moves no answers to the donor, yet it cuts city accuracy from 0.82 to 0.37 and binding
accuracy from 0.61 to 0.40, and replacing it with the batch mean does the same; it leaves the code number untouched
(0.99). Questions about a named person or relative therefore need layers 26--30, while the code question, which names
no one, does not. The block includes layer 30, the best probe layer for all three facts, which therefore holds
facts readably without carrying the answer either. One reading is that the middle layers keep \emph{which entity} the passage was about, the key the
question must match, while layer 44 keeps the value; we have not tested this directly.

\begin{table}[t]
\centering
\small
\caption{Block swaps in Mamba-2.8B at $d{=}256$: answer accuracy (batch-calibrated) / donor rate. Mean: block replaced
by the batch mean (accuracy only). Single 42--55: largest donor rate over single swaps of layers 42, 43, 45--48, 50, 55
(accuracy within 0.02 of clean in every case).}
\label{tab:blocks}
\setlength{\tabcolsep}{5pt}
\begin{tabular}{@{}lllll@{}}
\toprule
Swapped layers & \texttt{fact\_city} & \texttt{fact\_binding\_bal} & \texttt{fact\_number} & \texttt{sentiment} \\
\midrule
none (clean)              & .82        & .61        & .995       & .85 \\
single 42--55             & -- / .13   & -- / .14   & -- / .12   & -- / .56 \\
26--30                    & .37 / .14  & .40 / .13  & .99 / .13  & .84 / .52 \\
26--30, mean              & .31        & .38        & 1.00       & .87 \\
39--43                    & .58 / .27  & .48 / .21  & .92 / .18  & .84 / .55 \\
44--47                    & .34 / .53  & .24 / .40  & .26 / .84  & .77 / .61 \\
26--30 and 39--43         & .30 / .19  & .35 / .18  & .89 / .22  & .83 / .56 \\
\bottomrule
\end{tabular}
\end{table}

\paragraph{Gist and stance are not carried by any tested layer or block.}
For sentiment and opinion, only layer 44 (or the block 44--47) moves answers, and only modestly (donor rates
0.57--0.61 against 0.5); even swapping ten middle layers at once (26--30 and 39--43) leaves them almost unchanged. These
concepts are either spread across many layers or kept in layers we did not swap.

\FloatBarrier
\section{Replication on Mamba-2}
\label{sec:mamba2}

Mamba-2 replaces the per-channel decay of Mamba-1 with one decay per head and enlarges the state to $N{=}128$, eight
times more numbers per layer. We run the behavioral protocol on all five Mamba-2 sizes trained on the Pile
(130M--2.7B, same tokenizer), swaps of single layers in 130M (12 layers) and 2.7B (17 layers), and probes on seven
layers of 130M and on layers 28, 41 and 44 of 2.7B, the same relative depths as the key layers of Mamba-1-2.8B.

\begin{table}[t]
\centering
\small
\caption{Behavioral half-lives of Mamba-2 (tokens, batch-calibrated; binding: balanced two-way readout), with answer
accuracy at $d{=}0$ in parentheses where below 0.9, and Mamba-1-2.8B for comparison. n/d: not decodable at $d{=}0$.}
\label{tab:mamba2}
\setlength{\tabcolsep}{4pt}
\begin{tabular}{@{}lllllll@{}}
\toprule
Concept & 130M & 370M & 780M & 1.3B & 2.7B & Mamba-1 2.8B \\
\midrule
\texttt{fact\_city}   & 673 & 930 & 915 & 900 & 1848 & 1395 \\
\texttt{fact\_number} & 1015 & 1325 & 2460 & 2909 & 2650 & 2597 \\
binding (two-way)     & n/d (.52) & 11 (.66) & 23 (.89) & 304 (.67) & 333 (.83) & 247 (.85) \\
\texttt{sentiment}    & 281 (.70) & 568 & 794 & 265 & 1129 & 823 \\
\texttt{opinion}      & 47 (.58) & n/d (.54) & 1810 (.65) & 813 (.69) & 80 (.89) & 627 (.80) \\
\texttt{topic}        & 278 (.65) & 496 (.39) & 26 (.62) & 188 (.42) & 1 (.40) & n/d (.27) \\
\bottomrule
\end{tabular}
\end{table}

\paragraph{The behavioral pattern holds.}
At every size, Mamba-2 answers fact questions longer than it answers sentiment, stance or topic questions
(\cref{tab:mamba2}): numbers for 1{,}000--2{,}900 tokens and cities for 670--1{,}850. Binding is again the weak point.
At 370M and 780M the two-way choice fades within 11--23 tokens although the model answers it correctly 66--89\% of the
time at $d{=}0$, and at 1.3B and 2.7B it lasts about 300--330 tokens, close to Mamba-1-2.8B (247) and far below
Pythia-2.8B (about 1{,}750). The short life of relational binding is therefore not specific to Mamba-1. Topic is
answerable by the smaller Mamba-2 models (accuracy 0.62--0.65 at 130M and 780M) but not by 2.7B.

\begin{figure}[t]
\centering
\includegraphics[width=\linewidth]{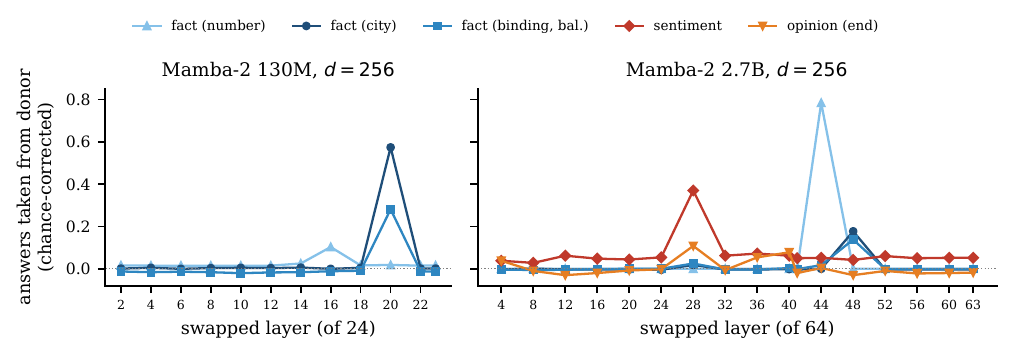}
\caption{State swaps in Mamba-2: share of answers taken from the donor, chance-corrected as in \cref{fig:ablation}.
Layer 20 of 130M carries cities and bindings, layer 44 of 2.7B numbers, layer 48 of 2.7B part of cities and bindings,
and layer 28 of 2.7B sentiment.}
\label{fig:ablation_m2}
\end{figure}

\paragraph{The same late layers carry factual answers.}
Swapping layer 44 of Mamba-2-2.7B makes the model report the donor's code number for 78\%, 81\% and 66\% of answers at
$d{=}64$, 256 and 1{,}024, the same layer index as in Mamba-1-2.8B (85\%, 84\%, 77\%), while no other swapped layer
moves numbers (\cref{fig:ablation_m2}). Cities and bindings follow layer 48 (donor rates 0.22--0.29) and weakly layer
28. In Mamba-2-130M, layer 20 carries cities (donor rates 0.77, 0.63 and 0.37) and bindings (0.44--0.48 at $d{=}64$),
again the same layer as in Mamba-1-130M; numbers follow layer 16 only weakly (0.19--0.22).

\paragraph{A middle layer carries sentiment.}
Unlike in Mamba-1, one swap moves gist-like answers: swapping layer 28 of Mamba-2-2.7B makes 66--69\% of sentiment
answers follow the donor (baseline 0.52) and 55--59\% of \texttt{opinion\_end} answers, and replacing it with the
batch mean lowers sentiment accuracy from 0.94 to 0.86. No single tested layer carries topic.

\paragraph{Readable and used layers coincide more often.}
In Mamba-2, layer 20 of 130M, the layer that carries city answers, is also its best probe layer for
cities (182 tokens) and bindings (135), with a frozen probe keeping cities for 171 tokens; layer 44 of 2.7B holds
\texttt{fact\_number} for 482 tokens, against 54 for the same layer of Mamba-1-2.8B. Across the probed layers the
ordering of passive decodability is as in Mamba-1 (130M: topic 1{,}256, sentiment 289, opinion 221, city 182, binding
135, number 71; 2.7B: topic 1{,}170, opinion 734, sentiment 666, number 482, binding 83, city 75), but the facts sit
closer to the other concepts. Residual-stream probes lose every concept within 0--13 tokens, as in Mamba-1.

\FloatBarrier
\section{Discussion}

\paragraph{Readable, usable, and used.}
Our three readouts give three different answers to ``how long does Mamba remember $X$?''. Probes, which measure what
an outside reader can extract from the state, favor coarse properties such as topic and stance, an ordering that
survives our controls except that equal class counts let numbers catch up with stance in the largest model; with
paired training data, Mamba-2.8B's state still holds every concept, facts included, after 4{,}096 tokens. The model's
answers, which measure what it can use, favor facts. Swaps, which measure what the answer depends on, place factual
values in a single late layer, layer 44 of 64 or 20 of 24 in both Mamba generations. In Mamba-1 that layer is not
among the best probe layers, and the middle layers with the longest probe-readable memories carry no answers, though
questions about people still need them; in Mamba-2 the answer layers are also good probe layers. Claims about what an
SSM ``remembers'' need to say which of these is meant.

\paragraph{Memory layers.}
Long probe-readable memories sit in a few narrow layers that alternate with layers that forget within a few tokens.
Because they are narrow, sparse layer sweeps underestimated best-layer half-lives up to 25-fold in 130M
and up to threefold in 2.8B even when sampling every third layer. Our swaps add a second caution: in Mamba-1 the probe
memory layers are not the layers that carry the model's answers, so they are not by themselves the right targets for
editing or compressing what a model remembers.

\paragraph{Methodological implications.}
(1)~Probe half-lives are data-dependent lower bounds and should be reported with a data-scaling curve.
(2)~Behavioral half-lives need calibration, and for concepts with a strong label preference the choice of calibration
changes the result, so both batch and content-free calibration should be reported.
(3)~Relational facts need a readout that separates binding from memory of the entities involved.
(4)~Interventions on the state, such as swaps, test what probes cannot: whether the information found is the
information used. (5)~Concept comparisons need controls for the number of classes, which explained a factor of
two to six of the gap between facts and the other concepts. (6)~Probe studies of SSMs need every-layer scans.

\paragraph{Relation to hybrid models.}
Both Mamba generations keep factual values usable for thousands of tokens but bind them to the right entity for only
a few hundred, where a Pythia Transformer of the same size keeps the binding for most of its context. This suggests
that in hybrids, attention layers are most useful for relational retrieval rather than for storing facts as such.
We plan to test this per concept in hybrids \citep{lieber2024jamba,nvidia2025nemotronh}.

\section{Limitations}
Our concepts are templated. That gives control over the inputs, but the text is not natural, and the results
should be replicated on real reviews, opinions and dialogue. Each example contains a single concept, so we do not measure interference between
many facts. Every-layer scans cover all of Mamba-130M but only layers 19--44 of Mamba-2.8B; the other Mamba-1 sizes
were sampled more sparsely, and Mamba-2 was probed at only seven (130M) and three (2.7B) layers, so best-layer values
for those models are lower bounds. The 2.8B controls were run at layers 28 and 41 only. The main-sweep bootstrap
resamples examples, which ignores repeated templates and is therefore anti-conservative, although held-out-template
cross-validation gives similar values. Few-shot prompting lowered rather than raised behavioral half-lives, so the
verbalization account of the gap between post-question readouts and answers remains untested. The Pythia comparison
is behavioral, limited to 1{,}856 tokens by Pythia's context, and compares architectures trained with different
recipes. Swaps replace only the SSM state, with donors drawn from the same batch, at three distances; in Mamba-1-2.8B
layer 30 was swapped only as part of a block, and in Mamba-2 only every fourth layer was swapped. Our reading of the
middle-layer blocks as holding the asked-about entity is untested. The main sweep and the Mamba-1 layer scans stored
features in float16 before probing; the mechanism, control and causal runs used float32.

\section{Conclusion}
We introduced per-concept memory half-lives for SSMs and measured them with every-layer probes, calibrated answers
and state swaps in two Mamba generations, with a Transformer baseline. Probes find gist and stance readable longer
than facts, in a few narrow layers that sparse sweeps miss, and the ordering survives controls; with paired training
data, though, the largest model's state still holds every concept after 4{,}096 tokens. The models' answers keep
facts longest, for 1{,}400--2{,}600 tokens at 2.8B, but bind a city to the right person for only 250--330 tokens, far
less than a Transformer of the same size. Swapping a single late layer's state redirects factual answers in both
Mamba-1 and Mamba-2. In Mamba, what a probe can read and what the model uses can sit in different layers. Our code
measures both and can be applied to other recurrent and hybrid architectures.

\paragraph{Code and data availability.} Code, concept templates and instructions to reproduce all experiments are
available at \url{https://github.com/nurajrimal/mamba-memory-halflife}.

\bibliographystyle{plainnat}
\bibliography{references}

\clearpage
\appendix
\section{Additional results}

\begin{table}[H]
\centering
\small
\caption{Full main-sweep results for Mamba-130M (half-life in tokens): SSM state with linear and MLP probes,
frozen-transfer probe, and residual stream.}
\label{tab:full}
\begin{tabular}{@{}llrrrrrr@{}}
\toprule
Readout & Concept & L0 & L5 & L9 & L14 & L18 & L23 \\
\midrule
\multirow{6}{*}{SSM, MLP}
& fact\_city    & 2  & 3  & 2  & 15  & 3   & 3 \\
& fact\_binding & 2  & 2  & 2  & 6   & 3   & 2 \\
& fact\_number  & 2  & 2  & 2  & 7   & 9   & 2 \\
& sentiment     & 5  & 9  & 25 & 152 & 39  & 10 \\
& opinion       & 2  & 3  & 6  & 73  & 10  & 3 \\
& topic         & 29 & 73 & 64 & 250 & 158 & 32 \\
\midrule
\multirow{6}{*}{SSM, transfer}
& fact\_city    & 2 & 2  & 2 & 4  & 3 & 3 \\
& fact\_binding & 2 & 2  & 2 & 3  & 2 & 3 \\
& fact\_number  & 2 & 2  & 2 & 2  & 2 & 2 \\
& sentiment     & 2 & 3  & 4 & 3  & 3 & 4 \\
& opinion       & 2 & 2  & 2 & 2  & 2 & 2 \\
& topic         & 2 & 15 & 5 & 14 & 3 & 11 \\
\midrule
\multirow{6}{*}{Residual, linear}
& fact\_city    & 2 & 2 & 2 & 2 & 2 & 3 \\
& fact\_binding & 2 & 2 & 2 & 2 & 2 & 2 \\
& fact\_number  & 2 & 2 & 2 & 2 & 2 & 2 \\
& sentiment     & 2 & 2 & 2 & 2 & 3 & 3 \\
& opinion       & 2 & 3 & 2 & 2 & 3 & 3 \\
& topic         & 2 & 3 & 3 & 4 & 5 & 12 \\
\bottomrule
\end{tabular}

\vspace{2pt}
{\footnotesize Values of 2--3 tokens lie below the first measured distance ($d=8$) and are set by interpolation; the
reruns add $d\in\{1,2,4\}$.}
\end{table}

\begin{table}[H]
\centering
\small
\caption{Mechanism run, Mamba-130M: layer 9, and the concept signal's share of state variance (SNR) at layer 14.}
\label{tab:mech-extra}
\begin{tabular}{@{}lrrrrrc@{}}
\toprule
& \multicolumn{5}{c}{Layer 9 half-life} & Layer 14 SNR \\
\cmidrule(lr){2-6}
Concept & 25\% & 50\% & 100\% & q-SSM & q-res & $d{=}0 \rightarrow d{=}1024$ \\
\midrule
fact\_city    & 4   & 5   & 6   & 24  & 41  & $6.2{\times}10^{-2} \rightarrow 2.7{\times}10^{-5}$ \\
fact\_binding & 5   & 5   & 7   & 40  & 107 & $2.1{\times}10^{-2} \rightarrow 9.1{\times}10^{-6}$ \\
fact\_number  & 4   & 6   & 7   & 7   & 8   & $1.6{\times}10^{-1} \rightarrow 1.3{\times}10^{-5}$ \\
sentiment     & 77  & 90  & 115 & 235 & 181 & $1.3{\times}10^{-1} \rightarrow 9.0{\times}10^{-5}$ \\
opinion       & 36  & 43  & 53  & 87  & 52  & $2.6{\times}10^{-2} \rightarrow 2.4{\times}10^{-5}$ \\
topic         & 128 & 150 & 172 & 785 & 616 & $3.1{\times}10^{-1} \rightarrow 3.5{\times}10^{-4}$ \\
\bottomrule
\end{tabular}
\end{table}

\begin{table}[H]
\centering
\small
\caption{State swaps in Mamba-130M: donor rate (share of answers matching the donor's label) by swapped layer.
Clean batch-calibrated accuracy in the first column.}
\label{tab:swap130}
\setlength{\tabcolsep}{4pt}
\begin{tabular}{@{}llrrrrrrr@{}}
\toprule
Concept & $d$ & clean & L4 & L9 & L14 & L18 & L20 & 9+14+18 \\
\midrule
\texttt{fact\_city}         & 64  & .910 & .121 & .121 & .122 & .122 & \textbf{.603} & .122 \\
                            & 256 & .728 & .131 & .129 & .130 & .122 & \textbf{.515} & .129 \\
\texttt{fact\_number}       & 64  & .897 & .122 & .129 & .130 & .131 & \textbf{.259} & .134 \\
                            & 256 & .645 & .128 & .133 & .131 & .138 & \textbf{.240} & .136 \\
\texttt{fact\_binding\_bal} & 64  & .443 & .138 & .136 & .141 & .139 & \textbf{.389} & .134 \\
                            & 256 & .385 & .135 & .135 & .130 & .128 & \textbf{.338} & .129 \\
\texttt{sentiment}          & 64  & .681 & .522 & .515 & .537 & .512 & .542 & .534 \\
                            & 256 & .639 & .522 & .510 & .532 & .520 & .551 & .537 \\
\bottomrule
\end{tabular}
\end{table}

\section{Implementation details}
\begin{itemize}[leftmargin=1.2em,itemsep=1pt]
  \item Models: \texttt{state-spaces/mamba-\{130m,370m,790m,1.4b,2.8b\}-hf}, float32, run with our stateful PyTorch
        forward pass (no custom kernels).
  \item Main sweep: 800 examples per concept; six evenly spaced layers per model (\{0,5,9,14,18,23\} for 130M,
        \{0,9,19,28,38,47\} for 370M, 790M and 1.4B, \{0,13,25,38,50,63\} for 2.8B); distances $\{0, 8, 16, 32, \dots, 4096\}$
        (doubling); concept end position $E=128$; features stored in float16.
  \item Probes: Adam (lr $10^{-3}$, 300 full-batch steps), $L_2$ grid $\{10^{-4},\dots,1\}$ selected on a 20\% inner
        validation split; MLP with 256 hidden units; 5-fold cross-validation; 500 bootstrap resamples.
  \item Behavioral readout: first-token log-probabilities of the $K$ answer candidates after the question; batch
        calibration per distance, recomputed in each bootstrap resample; content-free calibration from 64
        \textit{N/A} passages per concept.
  \item Causal runs: 800 examples per concept; swaps, zeroing and leave-one-out batch-mean replacement of the SSM
        state at $d\in\{64,256,1024\}$; batches of 64 (130M) and 32 (2.8B), donor = next example in the batch.
  \item Dense layer scan: layers \{14,17,19,22,25,28,31,34\} of 1.4B (\texttt{fact\_city}, \texttt{fact\_number}, topic)
        and \{19,22,25,28,31,35,38,41,44\} of 2.8B (all six concepts); otherwise as the main sweep.
  \item Mechanism run: matched groups (200$\times$8, 800$\times$2 or 400$\times$4); folds, inner validation split and
        data subsets drawn by group; layers \{9,14,18\} of 130M and \{28,41\} of 2.8B; features stored in float32.
  \item Controls (130M): layers \{9,14,18\}; seeds 1 and 2; cross-validation folds by template; distractor stream
        without paragraphs mentioning any answer city or number; first two classes of each concept ($K{=}2$); four solved
        examples prepended to each passage.
  \item Every-layer scans: all 24 layers of Mamba-1-130M and layers 19--44 of Mamba-1-2.8B, six concepts, 800 examples,
        features stored in float16; 2.8B controls at layers 28 and 41.
  \item Mamba-2: \texttt{state-spaces/mamba2-\{130m,370m,780m,1.3b,2.7b\}} with the GPT-NeoX-20B tokenizer, float32,
        our chunked-scan reimplementation; behavior at all sizes, swaps and leave-one-out mean replacement of single
        layers at $d\in\{64,256,1024\}$, probes with features in float16.
  \item Pythia baseline: \texttt{EleutherAI/pythia-\{160m,410m,1.4b,2.8b\}}, same concepts, distractors and questions,
        key--value cache cropped back after each question; distances up to 1{,}856.
  \item Hardware: NVIDIA RTX A6000 (48\,GB) and RTX PRO 6000 Blackwell (96\,GB) GPUs; about 100 GPU-hours of
        wall-clock time in total, partly on GPUs shared with other jobs.
\end{itemize}

\end{document}